\documentclass[10pt]{article}
\usepackage[preprint]{tmlr}
\usepackage{amsmath,amssymb,amsthm}
\usepackage{graphicx}
\usepackage{booktabs}
\usepackage{enumitem}
\usepackage{url}
\usepackage{float}
\usepackage{placeins}
\usepackage{hyperref}
\hypersetup{hidelinks}

\theoremstyle{definition}
\newtheorem{definition}{Definition}

\makeatletter
\renewcommand{\@maketitle}{%
  \vbox{\hsize\textwidth
    \centering
    {\LARGE\bfseries\sffamily \@title\par}
    \vskip 0.16in
    {\normalsize\bfseries \@author\par}
    \vskip 0.3in minus 0.1in
  }%
}
\makeatother

\title{Skill Discovery as a New Mode\\of Transcendence in AI models}
\author{Nazim Abdeerhmane Aouni\\{\normalfont\small\itshape mn\_aouni@esi.dz}}

\begin{document}
\raggedbottom
\maketitle

\begin{abstract}
Understanding when artificial intelligence systems use skills beyond those demonstrated by their training sources is an important research question. Prior work on transcendence has studied gains from denoising, selection, generalization, and composition, while leaving skill discovery as an open question. We formalize skill discovery relative to a closure of expert behaviors and introduce a controllable framework based on sorting trajectories, where expert algorithms and their compositions can be checked explicitly. Using this framework, we examine circumstances under which a model uses a genuinely new skill through imitation alone, temperature sampling, and external reward feedback at test time. Discovery occurs occasionally, including under imitation and sampling on short arrays. With test-time reward feedback, the model sometimes selects a valid novel solution that outperforms those in the experts' closure.
\end{abstract}

\section{Introduction}

AI systems are increasingly used to solve problems whose solutions can be checked but are difficult to construct. This creates a practical and scientific reason to study not only whether a system performs well, but also what kind of behavior produced its performance. An improvement may come from recombining known solutions, selecting among specialists, correcting errors, or producing a skill absent from the training sources. Distinguishing these mechanisms matters when we want to understand the capabilities a system has acquired.

There are concrete examples of machine-generated ideas that invite this distinction. AlphaTensor used reinforcement learning to find new, provably correct matrix multiplication algorithms, including algorithms that improve known operation counts for particular matrix sizes~\citep{fawzi2022}. FunSearch combined a language model with program search to find new cap-set constructions and heuristics for online bin packing~\citep{romera2024}. In physics, AI Feynman recovered symbolic equations from the established equations in the Feynman Lectures; this demonstrates equation discovery from data while remaining distinct from discovering a previously unknown physical law~\citep{udrescu2020}. Such cases motivate careful tests of novelty: a candidate can be new to a model while still following from known procedures or supplied structure.

The same question arises in studies of model-generated proofs and scientific reasoning. AlphaProof generated and formally verified solutions to three non-geometry problems from the 2024 International Mathematical Olympiad by searching over proof steps in Lean~\citep{hubert2026alphaproof}. The verified proof traces provide concrete machine-generated strategies, but success alone does not establish whether a strategy is new or a recombination of known ideas. Formalizing the comparison class and measuring when a model actually uses a candidate behavior can turn qualitative examples into testable claims.

Prior work on transcendence asks when an imitative model can achieve higher reward than every expert that generated its data. Zhang et al. analyze this phenomenon in chess and show how low-temperature sampling can denoise expert errors~\citep{zhang2024}. Abreu et al. organize transcendence into denoising, selection, and generalization in a controlled knowledge-graph setting~\citep{abreu2025}. Both works distinguish their studied mechanisms from the stronger question of producing skills outside what the expert sources can yield; skill discovery is left as an open direction. We take up that direction by defining novelty relative to a closure that includes the transformations available in a given setting.

Related research studies skill composition, weak-to-strong generalization, reinforcement learning, self-play, and human-AI knowledge transfer. These lines show that models can combine known skills, elicit latent capabilities, improve through search or feedback, and sometimes expose concepts that people can learn. However, the comparison class is often an opaque pretrained model or a set of expert demonstrations without an enumerated closure. As a result, better performance or an apparently novel solution does not by itself establish that the behavior lies outside all relevant expert combinations.

This paper makes three contributions. First, we formalize an operational, closure-relative criterion for skill discovery at depth $d$ and define useful discovery through surplus reward over that closure. Second, we develop a controllable sorting framework that stores expert algorithms as executable procedures and checks trajectories against a specified set of expert behaviors and compositions. Third, we evaluate imitation-only decoding, temperature sampling, and external reward feedback at test time to characterize when valid trajectory novelty and per-input reward gains appear in this setting.

The remainder of the paper is organized as follows. Section~2 presents the formalization of transcendence and skill discovery. Section~3 describes the sorting environment, model, data, and evaluation metrics. Section~4 reports the three experiments, followed by a discussion of their implications in Section~5. Section~6 reviews related work, and Section~7 concludes with limitations and directions for future research.

\section{Formalizations}

\paragraph{Setting} Adapted from~\citep{zhang2024,abreu2025}.
Let $\mathcal{X}$ be the input space, $\mathcal{Y}$ the output space, and
$\mathcal{F}$ a class of predictors $f(\cdot\mid x)\in\Delta(\mathcal{Y})$.
Experts $f_1,\dots,f_k\in\mathcal{F}$ generate a dataset: the input $x$ is
drawn from $p\in\mathcal{P}(\mathcal{X})$ and the output from one of the
experts, which defines a data distribution $\mathcal{D}$ over
$\mathcal{X}\times\mathcal{Y}$ with conditional $f_{\mathcal{D}}(y\mid x)$.
A learner chooses
$\hat f=\arg\min_{f\in\mathcal{F}}\mathbb{E}_{x\sim p}\,
H\big(f_{\mathcal{D}}(\cdot\mid x),f(\cdot\mid x)\big)$,
where $H$ is the cross-entropy.

We measure quality with a reward $r:\mathcal{X}\times\mathcal{Y}\to\mathbb{R}$
such that, for every $x$, $r(x,\cdot)$ is not constant. For a test
distribution $p_{\mathrm{test}}$ over $\mathcal{X}$,
\[
  R_{p_{\mathrm{test}}}(f)=\mathbb{E}_{x\sim p_{\mathrm{test}}}\big[r_x(f)\big],
  \qquad
  r_x(f)=\mathbb{E}_{y\sim f(\cdot\mid x)}\big[r(x,y)\big].
\]

\begin{definition}[Transcendence]
Following~\citep{zhang2024},
The learner transcends the experts if
$R_{p_{\mathrm{test}}}(\hat f)>\max_{i\in[k]}R_{p_{\mathrm{test}}}(f_i)$.
\end{definition}

\begin{definition}[Skill]
A \emph{skill} is a partial map $s:\mathcal{X}_s\to\mathcal{Y}$ defined on a
set of contexts $\mathcal{X}_s\subseteq\mathcal{X}$ (where it applies).
The skill of expert $f_i$ is its most likely output on the contexts
$\mathcal{X}_i$ where it appears in $\mathcal{D}$:
\[
s_i(x)=\arg\max_y f_i(y\mid x),
\qquad x\in\mathcal{X}_i,
\]
assuming the maximizer is unique.
We write $S(\mathcal{D})=\{s_1,\dots,s_k\}$.
\end{definition}

\begin{definition}[Behavior]
A \emph{behavior} is a skill defined on all of $\mathcal{X}$.
\end{definition}

\begin{definition}[Closure of the experts' skills at depth $d$]
Fix the operations available in the setting:
\begin{itemize}[leftmargin=2em, itemsep=1pt]
  \item \emph{denoising}: $\mathrm{maj}(s_1,\dots,s_m)(x)$ is the most frequent
        value among $\{s_j(x): j\in[m],\ x\in\mathcal{X}_{s_j}\}$, considering
        only skills defined at $x$;
  \item \emph{selection}: $\mathrm{sel}_g(s_1,\dots,s_m)(x)=s_{g(x)}(x)$ for
        any selector $g:\mathcal{X}\to[m]$ with $x\in\mathcal{X}_{s_{g(x)}}$;
  \item \emph{generalization}: a set $\mathcal{E}$ of extension operators
        $e$ with $\mathcal{X}_s\subseteq\mathcal{X}_{e(s)}$ and
        $e(s)=s$ on $\mathcal{X}_s$ (extension to new contexts through the
        shared structure of the setting~\citep{abreu2025});
  \item \emph{composition}: a set $\mathcal{C}$ of binary operators
        $c(s,t)$ that build a new skill from two skills.
\end{itemize}
For a set of skills $S$, let $\Phi(S)$ be the smallest set containing $S$ and
closed under denoising, selection and $\mathcal{E}$. Define
\[
  S_0=\Phi\big(S(\mathcal{D})\big),\qquad
  S_{j+1}=\Phi\Big(S_j\cup\{c(s,t): c\in\mathcal{C},\ s,t\in S_j\}\Big),
\]
and
\[
  \mathrm{Cl}_d(\mathcal{D})=\{\,b\in S_d : \mathcal{X}_b=\mathcal{X}\,\}.
\]
The depth of a behavior is the smallest $j$ such that $b\in S_j$, i.e.\ the
minimal number of composition steps needed to build it from
$S(\mathcal{D})$. For $x\in\mathcal{X}$, write
$\mathrm{Cl}_d(\mathcal{D})(x)=\{b(x): b\in\mathrm{Cl}_d(\mathcal{D})\}$.
Let $\mathcal{F}_{\mathrm{Cl}_d}\subseteq\mathcal{F}$ be the predictors that,
for every $x$, put all their mass on $\mathrm{Cl}_d(\mathcal{D})(x)$
(per-context mixtures and selections of behaviors in the closure), and let
\[
  R^\star_{\mathrm{Cl}_d}=\sup_{f\in\mathcal{F}_{\mathrm{Cl}_d}}R_{p_{\mathrm{test}}}(f)
  \;\ge\;\max_{i\in[k]}R_{p_{\mathrm{test}}}(f_i).
\]
\end{definition}

\noindent By construction $S_j\subseteq S_{j+1}$, hence
$\mathrm{Cl}_d(\mathcal{D})\subseteq\mathrm{Cl}_{d+1}(\mathcal{D})$ and
$R^\star_{\mathrm{Cl}_d}\le R^\star_{\mathrm{Cl}_{d+1}}$. The proof is given in Appendix~\ref{app:proofs}.

\begin{definition}[Distance to the closure]
Let $\rho:\mathcal{Y}\times\mathcal{Y}\to[0,1]$ be a normalized metric on
outputs. When outputs are finite sequences, we take the normalized edit
distance
\[
  \rho(y,y')=\frac{2\,\mathrm{ed}(y,y')}{|y|+|y'|+\mathrm{ed}(y,y')},
\]
where $\mathrm{ed}(y,y')$ is the Levenshtein distance, i.e.\ the minimal number
of insertions, deletions and substitutions turning $y$ into $y'$. For a behavior $\sigma$ and a context
$x$, define
\[
  \mathrm{dist}_d(\sigma,x)
  =\inf_{y\in\mathrm{Cl}_d(\mathcal{D})(x)}
    \rho\big(\sigma(x),y\big).
\]
When $\mathrm{Cl}_d(\mathcal{D})(x)$ is finite, the infimum is a minimum.
\end{definition}

For each context $x$, let $\mathcal{V}(x)\subseteq\mathcal{Y}$ denote the set
of outputs valid for the task.

\begin{definition}[Skill discovery at depth $d$]
A learner output $\hat f$ achieves \emph{skill discovery at depth $d$} with
distance threshold $\varepsilon>0$ and use rate $\delta>0$ if there is a
behavior $\sigma$ such that
\begin{enumerate}
  \item \textbf{(Validity and novelty)} $\sigma(x)$ is valid and
        $\mathrm{dist}_d(\sigma,x)\ge\varepsilon$ for
        $x$ in a set of positive $p_{\mathrm{test}}$-probability, i.e.\
        $\sigma(x)$ is valid and at least $\varepsilon$ away from every output
        the closure can produce on $x$; validity is specified by the task;
  \item \textbf{(Use)} $\Pr_{y\sim\hat f(\cdot\mid x)}[y=\sigma(x)]\ge\delta$
        on the same set of contexts, i.e.\ the model actually uses it.
\end{enumerate}
\end{definition}

\begin{definition}[Useful skill discovery at depth $d$]
$\hat f$ achieves \emph{useful skill discovery at depth $d$} with margin
$\Delta>0$ if it achieves skill discovery at depth $d$ (with some
behavior $\sigma$ and thresholds $\varepsilon,\delta>0$) and, in addition,
\begin{enumerate}
  \setcounter{enumi}{2}
  \item \textbf{(Surplus)}
        $R_{p_{\mathrm{test}}}(\hat f)-R^\star_{\mathrm{Cl}_d}\ge\Delta$.
\end{enumerate}
\end{definition}

\noindent The \emph{surplus} is the gap
$R_{p_{\mathrm{test}}}(\hat f)-R^\star_{\mathrm{Cl}_d}$:
the reward that $\hat f$ obtains above the best reward reachable by any
predictor that only uses the closure of the experts' skills. A discovery
without surplus is a novel behavior without aggregate reward improvement; a
useful discovery is one that also improves reward over the closure.

% ============================================================

\section{Experimental Framework}

\paragraph{Sorting trajectories.} The framework is an instrumented array machine. An input $x$ is an array of $n$ distinct values; the output $y$ is a sequence of comparison, write, and swap actions. The policy receives comparison outcomes but does not observe the values themselves. A comparison costs one unit, a write costs one unit, and a swap costs two writes. Thus $c(y)$ is the total number of comparisons and writes, and the reward is $r(x,y)=1/(1+c(y))$ for a valid trajectory and zero otherwise.

A trajectory is valid when every action is legal, the final main array is a sorted permutation of the input, and every pair of values adjacent in the final array has been compared directly. The certification requirement prevents a policy from receiving credit for a lucky ordering that it did not establish through comparisons. The experts are bubble, insertion, selection, and merge sort. The model receives no expert-identity token: it is trained on pooled expert trajectories, and comparison outcomes are supplied by the environment as actions are taken. Quicksort, heapsort, and shell sort are hidden reference algorithms: they do not appear in training data and are used to characterize candidate behaviors. A match to a hidden algorithm is evidence of discovery only when the matching trajectory is valid and lies outside the measured expert closure; a hidden algorithm can produce the same trajectory as an expert on a particular input.

\begin{figure}[H]
\centering
\includegraphics[width=0.52\linewidth]{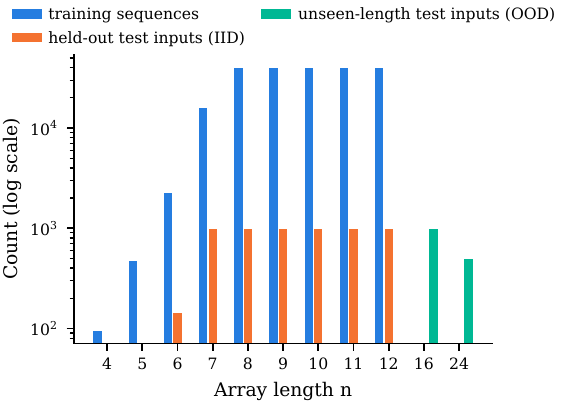}
\caption{Training sequences and evaluation inputs by array length. The model sees 96 sequences at $n=4$ and 40,000 at each of $n=8$--$12$; the full training set contains 219,008 sequences. The vertical axis is logarithmic.}
\label{fig:training-data}
\end{figure}

\paragraph{Model and training data.} The model is a decoder-only transformer with six layers, width 256, eight attention heads, no dropout, and 4.77 million parameters. It is trained from scratch by next-action prediction on 219,008 trajectories from the four experts at lengths $n=4$ through $n=12$. Each ordering contributes one trajectory per expert. The data include all orderings at $n=4$ and $n=5$, 80\% of orderings at $n=6$ and $n=7$, and 10,000 orderings at each length from $n=8$ through $n=12$. Training places arrays at randomized positions in a larger cell space. Each action is encoded as an operation token and two cell-index tokens; comparison outcomes are inserted by the environment rather than predicted. Training uses AdamW for 6,000 optimizer steps, with a batch of 128 sequences (micro-batches of 32), learning rate $6\times10^{-4}$, weight decay 0.01, and a one-cycle schedule with 5\% warmup. Training orderings are separated from held-out orderings at the same lengths; lengths $n=16$ and $n=24$ are out of distribution. Training from scratch removes pretraining as an unmeasured source of sorting behavior. The model learns its parameters only from the supplied trajectories generated by bubble, insertion, selection, and merge sort; quicksort, heapsort, and shell sort are absent from these training demonstrations. Consequently, similarity to a hidden algorithm at evaluation cannot be attributed to an explicit example of that algorithm or to inherited behavior from a pretrained model. It instead reflects behavior learned from the expert data and the sorting task. Figure~\ref{fig:training-data} shows the number of sequences used at each length, together with the held-out and out-of-distribution evaluation inputs.

\paragraph{Expert closure.} We use closure depth $d=1$ for the principal test sets. At depth zero, the closure contains the four expert trajectories. At depth one, we additionally enumerate $\mathrm{seq}_m(A,B)$ for each ordered pair of experts and each $m=0,\ldots,|A(x)|$, which runs the first $m$ operations of $A$ and then runs $B$ from the resulting machine state. We also enumerate $\mathrm{nest}_b(\mathrm{merge},A)$, which uses $A\in\{\text{bubble},\text{insertion},\text{selection}\}$ to sort merge-sort base runs of length at most $b$, for $b=2,\ldots,n-1$. Duplicate trajectories are removed. The resulting closure has mean sizes of about 338, 609, and 1,310 trajectories at $n=6$, $n=8$, and $n=12$, respectively. It does not include strided nesting or depth-two compositions, so all novelty claims are relative to this specified, finite closure. For $n\ge16$, we use $d=0$ because depth-one compositions are not evaluated at these lengths. We compare each candidate with the closure on the same input.

\paragraph{Metrics and operational decisions.} For each test set $X$, we use the uniform distribution over its inputs. Let $\pi(y\mid x)$ denote the decoding policy, $\mathcal{V}(x)$ the set of valid trajectories on input $x$, and $\mathrm{dist}_d(y,x)$ the distance from $y$ to the closest trajectory in the closure. We define $R(\pi)=\frac{1}{|X|}\sum_{x\in X}\mathbb{E}_{y\sim\pi(\cdot\mid x)}[r(x,y)]$ and $r_d^*(x)=\max_{y'\in\mathrm{Cl}_d(x)}r(x,y')$. We report validity $V$, discovery rate $D$, useful-discovery rate $U$, surplus $S$, and the auxiliary transcendence margin $T$:

\begin{table}[H]
\centering
\small
\begin{tabular}{@{}p{0.12\linewidth}p{0.32\linewidth}p{0.50\linewidth}@{}}
\toprule
Metric & Description & Formula \\
\midrule
$V$ & Probability of producing a valid trajectory, averaged over inputs. & $\displaystyle \frac{1}{|X|}\sum_{x\in X}\Pr_{y\sim\pi(\cdot\mid x)}[y\in\mathcal{V}(x)]$ \\
$D$ & Fraction of inputs on which a valid, sufficiently novel trajectory is used with probability at least $\delta$. & $\displaystyle \frac{1}{|X|}\sum_{x\in X}\mathbf{1}\!\left[\exists y\in\mathcal{V}(x):\mathrm{dist}_d(y,x)\ge\varepsilon,\ \pi(y\mid x)\ge\delta\right]$ \\
$U$ & Probability of a valid, novel trajectory that beats the closure on its input, averaged over inputs. & $\displaystyle \frac{1}{|X|}\sum_{x\in X}\Pr_{y\sim\pi(\cdot\mid x)}\!\left[y\in\mathcal{V}(x),\ \mathrm{dist}_d(y,x)\ge\varepsilon,\ r(x,y)>r_d^*(x)\right]$ \\
$S$ & Average-reward surplus over the closure benchmark $R^*$. & $\displaystyle R(\pi)-R^*$ \\
$T$ & Average-reward margin over the best individual expert. & $\displaystyle R(\pi)-\max_iR(f_i)$ \\
\bottomrule
\end{tabular}
\caption{Metrics used to distinguish valid behavior, novel behavior, per-input benefit, average improvement over the closure, and transcendence over any individual expert.}
\label{tab:metrics}
\end{table}

The thresholds are $\varepsilon=0.1$ for distance and $\delta=0.05$ for use; the measured coverage threshold is any nonzero discovery rate, so discovery means $D>0$. Useful skill discovery additionally requires positive surplus, with the lower 95\% confidence bound of $S$ above zero. We report $U>0$ separately because it records novel trajectories that beat the closure on individual inputs even when average surplus is negative. Since edit distance measures sequence-level deviation, redundant or spliced actions can satisfy this threshold; we therefore interpret discovery operationally as trajectory novelty and do not treat it as evidence of a coherent or reusable algorithm.

For $N=1$, trajectory probabilities are estimated by frequencies in the 128-sample pool for each input. For best-of-$N$, we reuse that same pool: the probability assigned to a sample of reward rank $i$ is $\binom{i-1}{N-1}/\binom{128}{N}$, with tied samples sharing probability equally. Thus the points at different $N$ are dependent summaries of one fixed pool, and a plateau in $D$ reflects this pool and the use threshold rather than independent replications.

The reward used for best-of-$N$ decoding is also used to compute average reward and the closure benchmark. For test-time feedback ($N>1$), $R^*$ is the per-input best reward among closure trajectories. For no-feedback, all-ordering splits with $n\le6$ use the exact adaptive closure benchmark: the best comparison decision tree whose choices depend only on comparison outcomes observed so far. Other no-feedback splits use the per-input closure oracle, which can condition on the input and is therefore a stricter, information-unmatched benchmark; negative surplus against it does not establish that an information-matched policy could not improve. We report $T=R(\pi)-\max_i R(f_i)$ to distinguish beating the best single expert from beating the richer closure.

\section{Experiments}

The experiments examine which circumstances produce discovery and which, if any, also produce useful skill discovery. Each experiment changes how the imitation-trained model generates or selects trajectories, allowing us to distinguish novelty from reward improvement.

\subsection{Experiment 1: imitation alone}

We first test whether imitation alone can produce operational trajectory novelty or useful discovery, without external feedback at decoding time. We evaluate greedy decoding ($\tau=0$) on training-length orderings, held-out orderings at lengths $6$--$12$, and unseen lengths $16$ and $24$.

\begin{figure}[H]
\centering
\includegraphics[width=\linewidth]{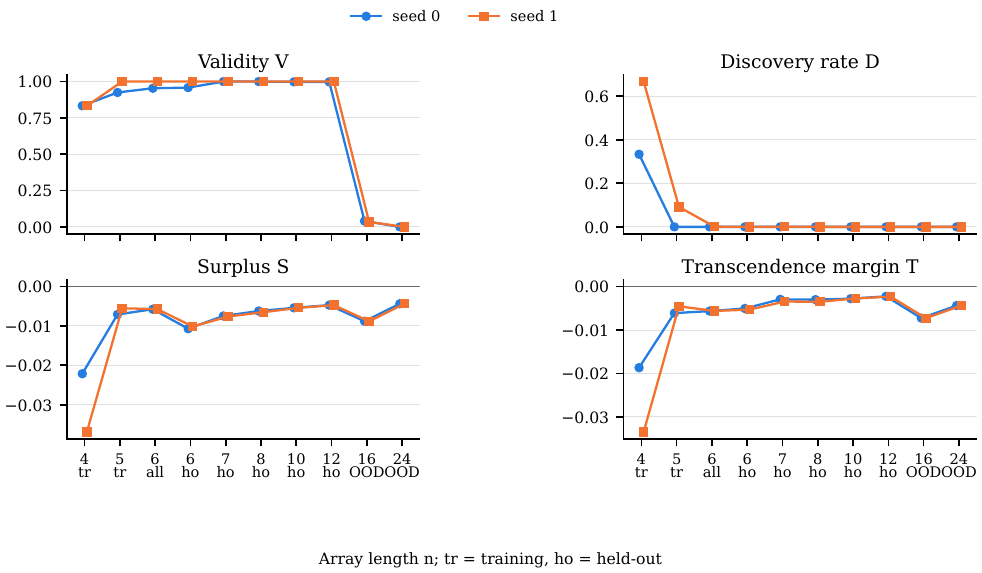}
\caption{Greedy imitation results across the evaluated test sets: validity, discovery rate, surplus over the closure benchmark, and transcendence margin. Operational trajectory novelty appears only on a small number of short-array inputs, and surplus remains negative.}
\label{fig:imitation}
\end{figure}

Figure~\ref{fig:imitation} summarizes validity, discovery, surplus, and transcendence across these evaluation sets.

\begin{figure}[H]
\centering
\includegraphics[width=0.82\linewidth]{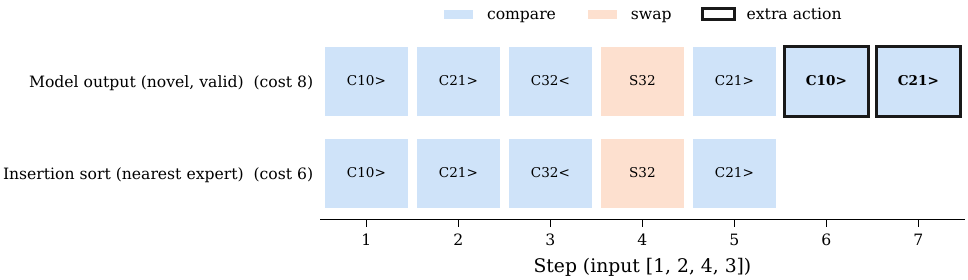}
\caption{Example of a trajectory meeting the operational novelty criterion under greedy imitation on input $[1,2,4,3]$. The output follows insertion sort and adds two redundant comparisons, so it is valid and outside the measured closure but costs 8 rather than 6. It does not represent a recovered sorting algorithm.}
\label{fig:discovery-example}
\end{figure}

Observed $D>0$ is confined to short orderings: all $n=4$ and $n=5$ inputs were present in training, and the full $n=6$ ordering set also includes training inputs. On held-out inputs, one $n=7$ case meets the criterion; none is observed at $n=8$--$12$. The example in Figure~\ref{fig:discovery-example} adds redundant comparisons to insertion sort, illustrating that the distance threshold can register a valid but less efficient trajectory rather than a reusable sorting skill. Because the shortest-length cases are training inputs and the $n=6$ set mixes seen and held-out orderings, these observations do not establish out-of-sample discovery. Validity collapses at the unseen lengths, so $D=0$ there is not informative about whether novel valid behavior could be produced. Across the displayed splits, $U=0$ and surplus is negative.

Thus, imitation alone produces occasional trajectories meeting the operational novelty criterion on short, mostly seen inputs. These trajectories do not improve reward over the closure and do not establish useful or reusable skill discovery.

\subsection{Experiment 2: temperature sampling}

We next test whether temperature sampling changes the occurrence of valid trajectories outside the measured expert closure. We draw 128 candidate trajectories per input from the imitation-trained model at temperatures $\tau=0.1,\ldots,1.0$ and $1.5$, and evaluate the single-sample policy ($N=1$). The test sets contain all 720 orderings at $n=6$ and 200 held-out orderings each at $n=8$ and $n=12$. The full $n=6$ set mixes training and held-out orderings.

\begin{figure}[H]
\centering
\includegraphics[width=0.47\linewidth]{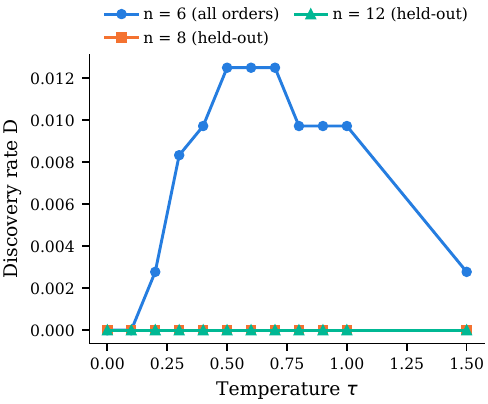}
\hfill
\includegraphics[width=0.47\linewidth]{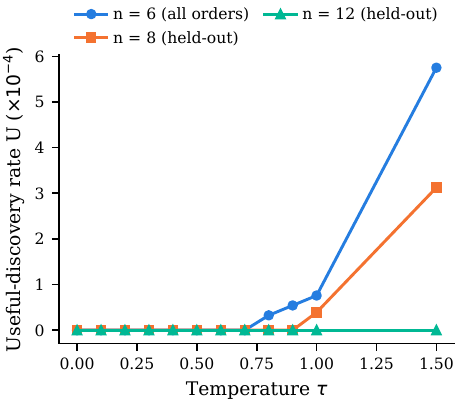}\\[1ex]
\includegraphics[width=0.47\linewidth]{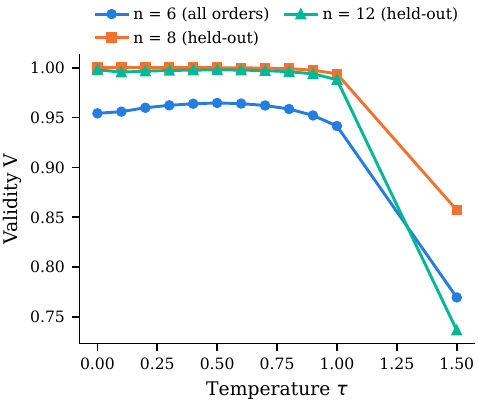}
\hfill
\includegraphics[width=0.47\linewidth]{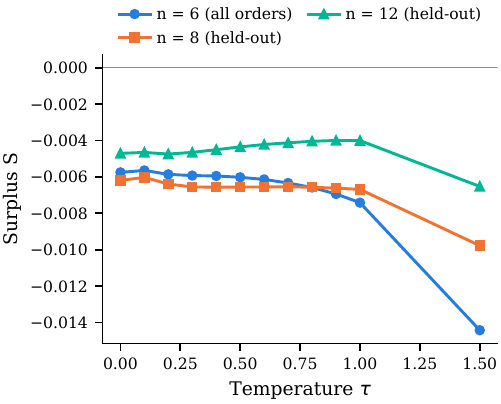}
\caption{Single-sample temperature results. Panels show discovery rate $D$ and useful-discovery rate $U$ (top), and validity $V$ and surplus $S$ (bottom), across test lengths.}
\label{fig:temperature}
\end{figure}

Figure~\ref{fig:temperature} compares the resulting discovery, useful-discovery, validity, and surplus rates across temperatures.

In the evaluated $n=6$ set, $D$ reaches $0.0125$ for $\tau=0.5$--$0.7$ (nine of 720 orderings) and falls to $0.0028$ at $\tau=1.5$; no $D>0$ is observed at $n=8$ or $n=12$. Because the $n=6$ set contains both training and held-out orderings, this peak is descriptive of the full permutation set rather than evidence of generalization. At $\tau=1.5$, $U$ reaches $0.00058$ at $n=6$ and $0.00031$ at $n=8$, while it remains zero at $n=12$. The high-temperature pools contain more valid trajectories outside the closure, but these candidates are spread across many different outputs and rarely reach the $\delta=0.05$ use threshold on an individual input. Validity also falls at $\tau=1.5$ to $0.77$, $0.86$, and $0.74$ at $n=6$, $n=8$, and $n=12$, respectively. Surplus remains negative; at $n=8$ and $n=12$, however, it is measured against the information-unmatched per-input oracle. Thus, this sweep shows occasional trajectory novelty in the evaluated samples but does not establish reliable useful discovery.

Across approximately 1.58 million sampled trajectories, no exact quicksort, heapsort, or shell-sort trajectory outside the measured expert closure is observed.

\subsection{Experiment 3: external feedback at test time}

We next examine reward-based selection from model-generated candidates. We reuse the temperature-sampling pools at $\tau=0.1,\ldots,1.0$ and $1.5$, selecting the highest-reward candidate for each input over $N\in\{1,2,4,8,16,32,64,128\}$. The model is unchanged and receives no reinforcement-learning fine-tuning. The plots show $\tau=1.5$, where the clearest evidence of trajectory novelty appears.

\begin{figure}[H]
\centering
\includegraphics[width=0.47\linewidth]{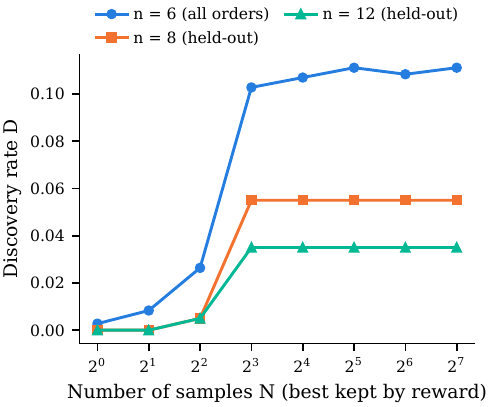}
\hfill
\includegraphics[width=0.47\linewidth]{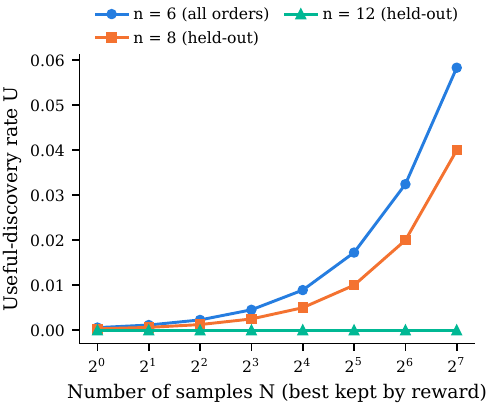}\\[1ex]
\includegraphics[width=0.47\linewidth]{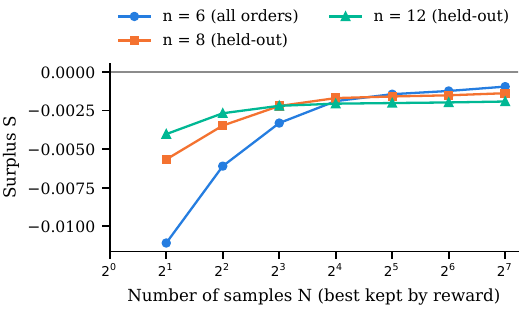}
\hfill
\includegraphics[width=0.47\linewidth]{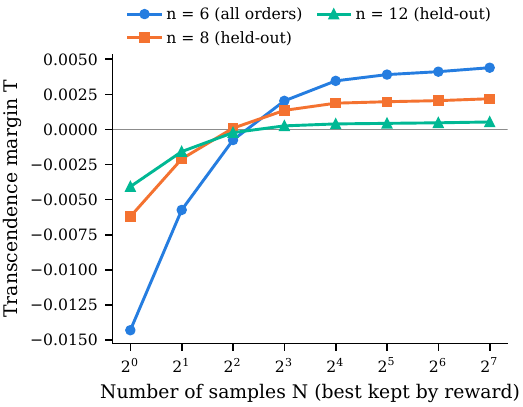}
\caption{Best-of-$N$ reward selection at $\tau=1.5$. Panels show discovery rate $D$ and useful-discovery rate $U$ (top), and surplus $S$ and transcendence margin $T$ (bottom). The $S$ panel omits $N=1$, whose no-feedback benchmark differs at $n=6$, while retaining the same $N$ axis for comparison.}
\label{fig:feedback}
\end{figure}

Figure~\ref{fig:feedback} shows how best-of-$N$ reward selection changes discovery, useful discovery, surplus, and the transcendence margin.

\begin{figure}[H]
\centering
\includegraphics[width=0.90\linewidth]{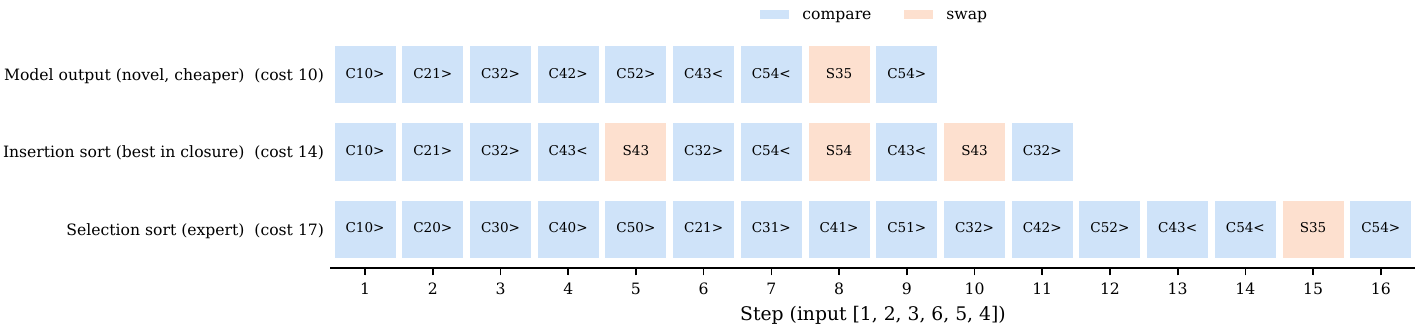}
\caption{Best-of-$N$ feedback selects a valid novel trajectory for $[1,2,3,6,5,4]$ at cost 10, versus 14 for the best closure trajectory.}
\label{fig:useful-example}
\end{figure}

At $N=128$ and $\tau=1.5$, the observed discovery rates are $0.111$, $0.055$, and $0.035$ at $n=6$, $n=8$, and $n=12$; on held-out inputs, discovery first appears at $\tau=1.0$ ($D=0.010$ at $n=8$ and $D=0.005$ at $n=12$). The full $n=6$ set again mixes seen and held-out orderings. At $\tau=1.5$ and $N=128$, $U$ is $0.058$ at $n=6$ and $0.040$ at $n=8$, indicating that the reward-selected candidate pool sometimes contains a valid novel trajectory with higher reward on its input than any trajectory in the measured closure; $U$ remains zero at $n=12$. The point estimates of the transcendence margin are positive on all three sets, while surplus remains negative across the tested temperatures and candidate counts; at this setting, $S$ is $-0.00095$, $-0.00138$, and $-0.00192$ for $n=6$, $n=8$, and $n=12$. Figure~\ref{fig:useful-example} shows one such trajectory for input $[1,2,3,6,5,4]$: under the implemented closure it has distance $0.44$ and costs 10, compared with 14 for the best closure trajectory. It combines an insertion-sort prefix with a selection-sort-like long-range swap and skips comparisons made unnecessary by earlier outcomes. This input-specific example does not establish that the trajectory remains novel under a broader composition class.

Thus, in this model-plus-reward-selection pipeline, feedback sometimes selects a valid trajectory that is better than every behavior in the measured closure on an individual input. These gains remain too localized to produce positive average surplus over the closure in this setting.

\section{Discussion}

Under the operational trajectory-level criterion, greedy imitation and temperature sampling occasionally produce valid outputs outside the measured closure on short arrays. The shortest-length imitation examples are training inputs, and the full $n=6$ sampling set mixes training and held-out orderings; these observations therefore provide limited evidence about generalization or reusable skills. In the evaluated samples, moderate temperature raises the single-sample discovery rate at $n=6$, while very high temperature increases candidate variety and reduces validity. Reward-based selection from high-temperature candidate pools also yields observed novelty on held-out $n=8$ and $n=12$ inputs. This pattern suggests a possible temperature tradeoff: the low-temperature sampling associated with denoising in prior transcendence work~\citep{zhang2024} may differ from the temperature that makes diverse candidates available for selection.

Reward-based selection yields input-specific trajectories with higher reward than the measured closure on some inputs, but average surplus remains negative. Because the study includes no non-learned search baseline, these results characterize the combined sampling-and-verification procedure rather than isolating the model's contribution to the per-input gains. The findings also depend on the chosen composition operators and distance threshold: redundant or spliced trajectories can count as novel, and a larger closure could change which outputs qualify. The comparison against the per-input closure oracle is conservative and information-unmatched when the policy has no test-time feedback. Replication across model initializations and tests with broader closures are needed before generalizing these observations.

Our conclusions concern one small sorting environment, one model scale, and the specified depth-one closure. The distance threshold, the allowed sequencing and nesting operators, and the trajectory-level criterion all affect what counts as novel; depth-two and other reasonable composition operators were not evaluated. At $n=6$, the sampling results combine training and held-out inputs, while the $n=4$ and $n=5$ imitation results use training inputs. Validity is near zero at $n=16$ and $n=24$, so the absence of discovery there is uninformative. Larger environments may contain skills with richer structure, where the closure must remain tractable or be approximated with explicit guarantees. The tested sampling and candidate-count ranges also leave open whether broader exploration can raise average surplus above the closure. We do not find exact recovery of any hidden sorting algorithm; our evidence concerns valid, input-specific trajectories outside the measured closure.

\section{Conclusion and Perspectives}

We formalized an operational, closure-relative criterion for skill discovery and introduced a controllable sorting framework for testing trajectory novelty. In the evaluated runs, imitation and temperature sampling occasionally produce valid trajectories outside the measured closure on short arrays, but the shortest imitation cases are training inputs and the full $n=6$ set mixes seen and held-out orderings. Reward-based best-of-$N$ selection from model-generated candidates sometimes finds an input-specific trajectory with higher reward than any trajectory in the measured closure. Average surplus remains negative in every tested condition, so these results do not establish aggregate useful discovery or a reusable sorting algorithm.

Future work should test larger environments in which skills have richer structure and the closure remains tractable or can be approximated with guarantees. It should extend temperature and candidate-count sweeps, characterize novel trajectories, and evaluate reinforcement-learning feedback during training. Replication across model initializations and comparisons with non-learned search would clarify the robustness and source of the observed gains. Experiments should also manipulate expert diversity and candidate exploration to identify when feedback expands the behavior distribution rather than only selecting from it. Broader reward functions and composition operators can test how sensitive discovery claims are to the chosen closure.

\section{Related Work}

\paragraph{Transcendence.} Transcendence studies whether an imitative model can achieve greater reward than every expert represented in its training data. Zhang et al. formalize the comparison and analyze denoising through low-temperature sampling in chess~\citep{zhang2024}. Abreu et al. extend this account with skill denoising, skill selection, and skill generalization, supported by theory and controlled knowledge-graph experiments~\citep{abreu2025}. Our formalization retains these mechanisms inside an expert closure and asks whether a model also produces behavior outside it.

\paragraph{Skill composition and reuse.} Work on skill composition studies how models combine and reuse known capabilities. Arora and Goyal analyze the emergence of complex skill tuples, and Skill-Mix provides evaluations for flexible skill combinations~\citep{arora2023,yu2024}. Voyager builds and reuses a library of code skills in an embodied environment~\citep{wang2024}. These studies illuminate how behavior can expand through composition; our closure explicitly treats such combinations as non-novel for the discovery criterion.

\paragraph{Learning beyond supervision.} Other work examines capabilities that appear beyond a training source. Weak-to-strong generalization studies when a stronger model can improve on labels from a weaker supervisor~\citep{burns2024}. Research on reinforcement learning with verifiable rewards debates whether improvements mainly reweight existing behaviors or expose strategies that are difficult to elicit from the base model~\citep{yue2025,wu2025,liu2025}. Yuan et al. study how reinforcement learning can teach new compositions of previously learned skills~\citep{yuan2026}; under our definition, these remain inside the closure when the composition operator includes them. Chrysomallis and Chalkiadakis combine implicit imitation with deep reinforcement learning and report performance beyond experts~\citep{chrysomallis2025}. These results motivate measuring behavior relative to an explicit closure rather than treating reward gains alone as evidence of discovery.

\paragraph{Discovery and skill learning.} Discovery has also been studied without expert imitation. AlphaZero's self-play has yielded concepts that can be extracted and taught to chess grandmasters~\citep{silver2018,schut2025}, while unsupervised skill discovery methods such as DIAYN learn diverse behaviors without an external reward~\citep{eysenbach2019}. These settings establish important forms of discovery, but they do not define novelty relative to the closure of a specified expert set. Maia models human chess behavior and reveals strengths and weaknesses in human-aligned play, without identifying whether a performance surplus comes from a skill outside its sources~\citep{mcilroy2020}.

\paragraph{Algorithm and scientific discovery.} Algorithm and scientific discovery systems illustrate the value of explicit verification. AlphaTensor searches for provably correct matrix multiplication algorithms, FunSearch evaluates generated programs against combinatorial objectives, and AI Feynman recovers equations from physics data~\citep{fawzi2022,romera2024,udrescu2020}. AlphaDev is especially close to our sorting setting: it uses deep reinforcement learning to discover faster fixed-length sorting routines~\citep{mankowitz2023alphadev}. These systems use formal or executable criteria to assess candidate solutions. Our framework asks a different question: whether a model trained by expert imitation produces trajectories outside a specified, computable expert closure.

\bibliographystyle{tmlr}
\bibliography{references}

\appendix
\section{Proofs}
\label{app:proofs}

We prove the monotonicity of the expert closure and its reward benchmark.

\noindent\textbf{Proof.}
By definition, $\Phi(A)$ contains $A$ for every set of skills $A$. Therefore,
\[
S_j\subseteq S_j\cup\{c(s,t):c\in\mathcal{C},\ s,t\in S_j\}
\subseteq S_{j+1}.
\]
Every behavior in $\mathrm{Cl}_d(\mathcal{D})$ is consequently in
$\mathrm{Cl}_{d+1}(\mathcal{D})$, so the predictors supported on the former
closure are also supported on the latter:
$\mathcal{F}_{\mathrm{Cl}_d}\subseteq
\mathcal{F}_{\mathrm{Cl}_{d+1}}$. Taking the supremum of the same reward over
these nested predictor classes gives
$R^\star_{\mathrm{Cl}_d}\le
R^\star_{\mathrm{Cl}_{d+1}}$. \qed

\section{Implementation details}
The input prefix contains start-cell and end-cell tokens. Each model-selected action is represented by an operation token and two cell-index tokens; a comparison outcome token is supplied by the environment, not predicted by the model. The vocabulary also contains start, separator, stop, and padding tokens. No expert identity is supplied. During training, array positions are shifted uniformly within a larger cell space. The operation budget per trajectory is $\max(40,\lceil1.25n^2\rceil)$; at the largest training length $n=12$, this gives at most 180 operations. The optimizer, learning schedule, batch size, and model dimensions are reported in Section~3.

\end{document}